\documentclass[10pt,twocolumn,letterpaper]{article}

\usepackage{cvpr}  
\usepackage{xspace}
\usepackage{amsmath,amssymb,booktabs,multirow}
\usepackage{graphicx}
\usepackage{siunitx}

\newcommand{\method}{CamCanon3R\xspace}

\usepackage{xcolor}

\definecolor{cvprblue}{rgb}{0.21,0.49,0.74}
\usepackage[pagebackref,breaklinks,colorlinks,allcolors=cvprblue]{hyperref}

\def\paperID{16}
\def\confName{3DV\xspace}
\def\confYear{2027\xspace}

\title{A Crop Is a Camera Change: Auditing Preprocessing-Induced\\
Geometry Drift in Feed-Forward 3D Reconstruction}

\author{Tingshuo Zhang$^{*}$ \qquad Yibo Liu$^{*}$ \qquad Shukai Zhang \qquad Jinshen He\\
Beijing University of Posts and Telecommunications\\
Yibo Liu: {\tt\small yibol9768@gmail.com}}

\begin{document}
\maketitle
{\let\thefootnote\relax\footnotetext{$^{*}$Equal contribution.}}
{\let\thefootnote\relax\footnotetext{Accepted to 3DV 2027. This is the author's version of the work.}}

\begin{abstract}
AI systems can now take a handful of photos of a scene and work out where each
photo was taken from and what the scene looks like in 3D. Before the photos
reach such a system, they are routinely cropped or resized to fit its input.
This seems harmless, but it is not: cropping a photo changes its geometry, as
if it had been taken with a different camera. We test whether two leading
systems account for this. They handle centered crops well, but when each photo
is cropped off-center at a different position, their estimate of which way
each camera is pointing becomes 3--5 degrees less accurate. The cause is where
the picture sits in the frame, not the content that was cut away: keeping
every pixel and only shifting the picture makes the errors even larger. To
measure this fairly, we build a simple procedure that records every crop and
compares the results in the original photo's coordinates. The fix is equally
simple: undoing the recorded crop before the photos go into the system
recovers most of the lost camera accuracy, without retraining. Comparing the system's answers under different crops also
reveals when it has gone wrong, without knowing the correct answer. In short,
a crop is a camera change and should be treated as one.
\end{abstract}

\section{Introduction}
\label{sec:introduction}

Recent AI models can take a few photos of a scene and, in a single step,
estimate where each photo was taken from and what the scene looks like in 3D
\cite{wang2024dust3r,wang2025vggt}. Before the photos reach such a model, they
are cropped, resized, or padded to fit its input. Users do this, and so does
the model's own loading code. It is usually treated as a harmless
implementation detail.

This detail hides a geometric fact: a crop changes the camera. Suppose we cut
away the left half of a photo. The scene and the camera that took it are
unchanged, yet the \emph{principal point}, the pixel straight ahead of the lens
that normally sits at the image center, now lies on the left edge of the new
image; resizing likewise changes the focal length. Geometrically, the cropped
photo is exactly what a different camera, with its lens shifted off-center,
would have taken from the same position~\cite{hartley2004multiple}. A model
that understands geometry should therefore report the same camera positions and
viewing directions as before, and only a different principal point. Yet several
leading models assume, explicitly or implicitly, that the principal point lies
at the image center~\cite{wang2024dust3r,wang2025vggt}, so an off-center crop
gives them a camera that this assumption cannot represent. Robustness studies
have examined changes in appearance and small 2D shifts
\cite{hendrycks2019corruptions,zhang2019shift}, but not this change of camera,
which in a multi-view input can differ from photo to photo. This raises a
simple question that, to our knowledge, has not been tested: do today's
reconstruction models notice when the camera has changed?

Answering it is harder than running the model twice and comparing the outputs,
for three reasons. First, the model does not see the crop we give it. Its own
loading code resizes the image again and trims it to a size the network
accepts, with its own rounding rules, so the transform that actually reaches
the network must be recovered exactly; even a small bookkeeping error here would
be mistaken for drift of the model. Second, each run describes its output in
its own coordinates: the cameras and 3D points come back in a coordinate frame
and at a scale of the model's own choosing, so comparing two runs directly
would report differences that are only changes of coordinates. Third, a crop
does two things at once: it moves the picture within the frame and removes part
of it, and when the model fails, either could be the cause. A naive comparison
can therefore report drift that is not there, or blame real drift on the wrong
cause.

\begin{figure*}[t]
  \centering
  \includegraphics[width=\textwidth]{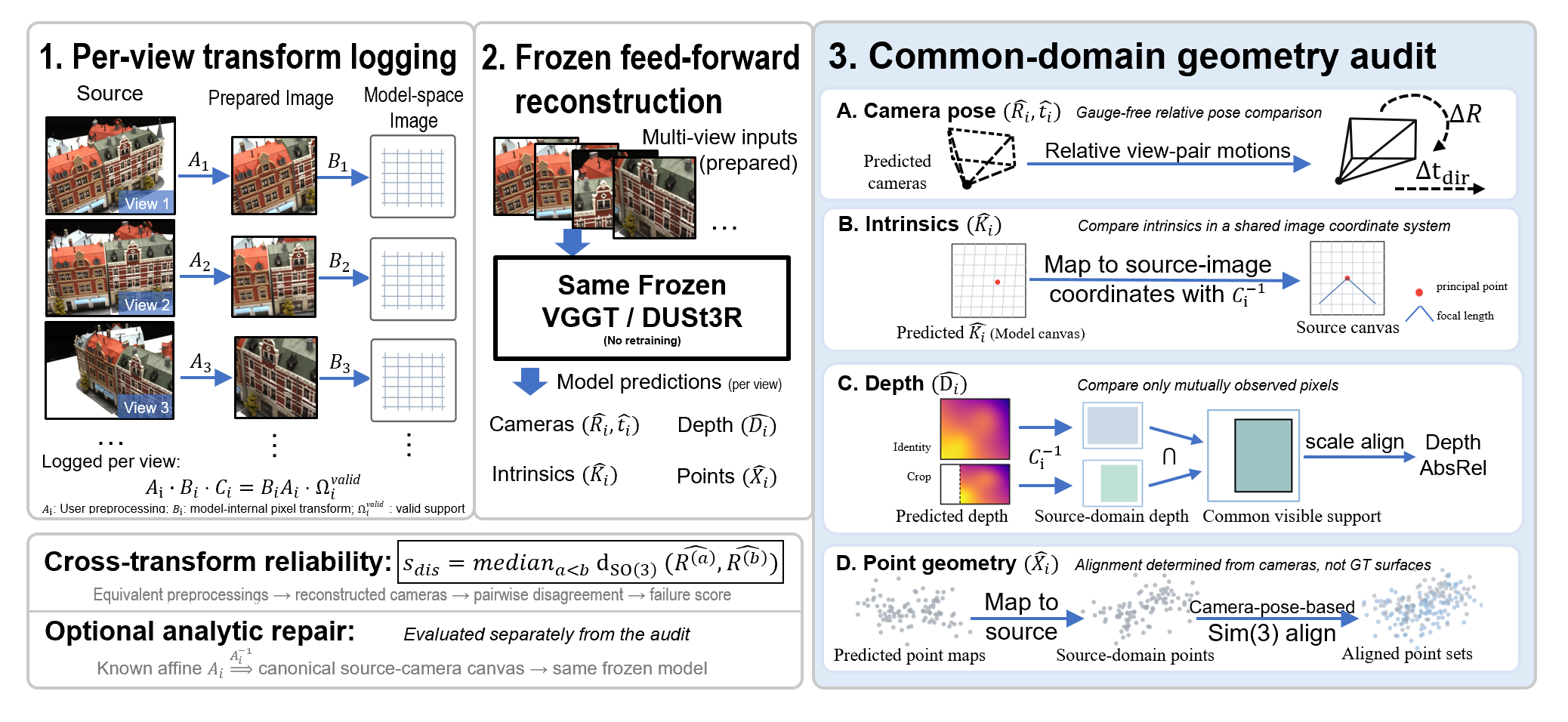}
  \caption{Overview of \method. For every view, we log the user transform
  $A_i$, the model loader's transform $B_i$, their composition $C_i=B_iA_i$,
  and which source pixels survive, then run the same unchanged model once per
  preprocessing variant. Cameras, intrinsics, depth, and points are compared
  in the original photo's coordinates (Sec.~\ref{sec:method}). The
  disagreement box is schematic: reported rankings use the score of
  Eq.~\eqref{eq:disagreement}. The $A_i^{-1}$ arrow denotes the repair of
  Eq.~\eqref{eq:canonical-repair}; pixels that were cut away stay missing.}
  \label{fig:method-overview}
\end{figure*}

We therefore build \method, an audit that removes these obstacles one by one
(Fig.~\ref{fig:method-overview}). For the first, it records every transform
each photo goes through on its way to the network, including the model's own
loading step, and maps all predictions back to the original photo. For the
second, it compares cameras only through their motions relative to one
another, which do not depend on the coordinates a model chooses, and compares
depth and 3D points only on pixels that every run can see. For the third, a
control keeps every original pixel and only moves the picture on a larger
canvas. With the audit in place, we can answer the question above. We test two
leading feed-forward models, DUSt3R~\cite{wang2024dust3r} and
VGGT~\cite{wang2025vggt}, on two standard benchmarks of real scenes, and the
answer is no: they do not notice. Centered crops barely matter, but once each
photo is cropped off-center at a different position, the error in which way
each camera points grows by 3--5 degrees. Moving the picture without removing
a single pixel does even more harm, so the cause is where the picture sits,
not what was cut away. Is this only because the models assume a centered
principal point? Only in part: recovering the cameras with the correct
intrinsics shrinks the drift, but does not remove it.

Because the damage comes from where the picture sits, it can be undone when
the crop is known: we paste the cropped photo back where it came from in the
original frame, fill the missing area with gray, and run the model on that.
Without any retraining, this recovers most of the lost rotation accuracy,
removes most of VGGT's added depth error, and leaves uncropped inputs
unchanged. The same reasoning also yields a warning signal. A model that
understands geometry should return the same cameras for different crops of the
same photos, so we run the model under several crops and measure how much its
cameras disagree. This flags failing cases without ground truth, more reliably
than simple cues such as the size of the crop offset, and at least as well as
the models' own confidence.

Our contributions are:
\begin{itemize}
  \item An audit that fairly measures how image preprocessing changes the
        output of 3D reconstruction models.
  \item Evidence that two leading models lose 3--5 degrees of rotation
        accuracy under off-center crops, caused by the position of the
        picture rather than the missing content.
  \item Two training-free tools: undoing a known crop recovers most of this
        accuracy, and disagreement across crops flags failures without ground
        truth.
\end{itemize}

\section{Related Work}
\label{sec:related_work}

\paragraph{Feed-forward 3D reconstruction and the camera.}
Classical pipelines recover cameras and 3D structure in stages: they match
features across images, solve for the cameras, and then fill in dense
geometry~\cite{schonberger2016sfm,yao2018mvsnet}. Recent models learn the whole
process end to end. VGGSfM, DUSt3R, MASt3R, and VGGT predict cameras, depth, 3D
point maps, or matches directly from images
\cite{wang2024vggsfm,wang2024dust3r,leroy2024mast3r,wang2025vggt},
\mbox{$\pi^3$}~\cite{wang2026pi3} removes the need for a reference view, and
later work extends these models to streaming input, large photo collections,
and moving scenes~\cite{wang2025cut3r,yang2025fast3r,zhang2025monst3r};
learned estimators such as PoseDiffusion~\cite{wang2023posediffusion} likewise
predict cameras from a few images. To keep training and inference simple, most
of these models fix an input convention: images are resized and cropped to a
fixed shape, and the principal point is assumed to lie at the image center, as
in DUSt3R's global alignment and VGGT's camera head. Other works show that
models generalize better when they know the camera:
NoPoSplat~\cite{ye2025noposplat} feeds the intrinsics to the network to recover
the correct scene scale, camera-aware spatial-reasoning
models~\cite{cameraawaremllm2026} inject the intrinsics and vary the camera
during training, and Cameras as Rays~\cite{zhang2024cameras} gives every image
patch its coordinate in the uncropped image, so that the network knows where a
crop came from. These works change the model or its training. We instead leave
the model untouched and test how it responds when its input breaks the
convention by a known amount; when the crop is known, our repair restores the
convention at the input, without retraining.

\paragraph{Sensitivity to image transformations.}
Neural networks are known to be unstable under small shifts, rescaling, or
rotations of the input: downsampling inside the network can make outputs jump
\cite{azulay2019small,zhang2019shift,engstrom2019spatial}, padding lets
networks learn where in the frame a pixel lies
\cite{kayhan2020translation,islam2020position}, and vision transformers show
similar effects through the way they split images into patches and encode
their positions~\cite{rojasgomez2024shift}. Benchmarks of common corruptions
test robustness to changes in appearance~\cite{hendrycks2019corruptions}. All
these studies ask whether a 2D output stays the same after the image changes.
Our question differs in two ways. First, the correct answer should \emph{not}
stay the same: a crop changes the camera in a known way, so a correct model must
change its intrinsics accordingly while keeping the relative camera motions
fixed. Second, with several views, each photo can be cropped differently, and
our results show that this is the most harmful case.

\paragraph{Detecting failures without ground truth.}
Disagreement among several predictions is a classical warning signal: deep
ensembles~\cite{lakshminarayanan2017ensembles} and test-time augmentation
\cite{ayhan2018tta} use the spread of predictions to flag likely errors, and
selective prediction lets a model abstain when it is unsure
\cite{geifman2017selective,geifman2019selectivenet}. Our failure score is a
geometric form of test-time augmentation. Because the effect of each crop on
the camera is known exactly, we undo that effect before comparing predictions,
so the score measures disagreement about the scene itself rather than the
spread caused by the crops. As in selective prediction, we evaluate how well
the score ranks failures; producing calibrated probabilities
\cite{guo2017calibration,ovadia2019uncertainty} is a separate goal.

\section{Method}
\label{sec:method}

\method audits a frozen reconstruction model. The input is a set of photos
$\{I_i\}$ of a scene with cameras $P_i=K_i[R_i\mid t_i]$: $R_i$ and $t_i$ say
where camera $i$ stands and which way it points, and $K_i$ holds its focal
length and principal point. Under each preprocessing variant $a$, such as a
crop, every photo goes through a transform before reaching the model, which
returns cameras, per-pixel depth, and 3D points. The audit asks whether these
outputs change exactly as geometry predicts. Sec.~\ref{sec:method-geometry}
states this prediction; Secs.~\ref{sec:method-tracking}--\ref{sec:method-causes}
handle the three obstacles of Sec.~\ref{sec:introduction} in turn: tracking the
transform, comparing runs, and separating causes; Sec.~\ref{sec:method-tools}
builds two tools on top. Each variant is a separate run of the same unchanged
model (Fig.~\ref{fig:method-overview}).

\subsection{What a crop does to the camera}
\label{sec:method-geometry}
Cropping, resizing, and padding only move and scale pixel coordinates, so each
can be written as a $3\times3$ matrix $A_i^{(a)}$ acting on homogeneous pixels
$\mathbf x=(u,v,1)^\top$. Applying it gives the camera
\begin{equation}
  P_i^{(a)}=A_i^{(a)}K_i[R_i\mid t_i].
  \label{eq:camera-update}
\end{equation}
Only the intrinsics change; where the camera stands and which way it points do
not. A model that handles the crop correctly should therefore return the same
relative camera motions as on the uncropped photos, together with the
intrinsics $A_i^{(a)}K_i$. The transform is invertible as a map between
coordinates, but a crop also discards content, so we also store which original
pixels survive, $\Omega_{i,\mathrm{valid}}^{(a)}$.

\subsection{Tracking every transform}
\label{sec:method-tracking}
The user's transform is not the last one: each model's loading code resizes,
crops, or pads the image again, with its own rules and integer rounding.
DUSt3R keeps the aspect ratio, resizes, center-crops to a multiple of its patch
size, and applies a square-input rule; VGGT either crops or pads, depending on
its mode. We write this second step as $B_i^{(a)}$, read it from the loader's
actual, rounded parameters, and record the full chain from the original photo
to the model's input:
\begin{equation}
  C_i^{(a)}=B_i^{(a)}A_i^{(a)}.
  \label{eq:composed-affine}
\end{equation}
Every record checks that the model's output size matches the size implied by
$C_i^{(a)}$, and repeated identity runs and composition tests confirm that this
bookkeeping is exact. Any change that remains is therefore caused by the model,
not by our accounting.

\subsection{Comparing runs on common ground}
\label{sec:method-compare}
Each run returns its outputs on its own input canvas, in its own world frame,
and at its own scale. We compare runs only through quantities that do not
depend on these choices.

\paragraph{Cameras.}
We map the predicted intrinsics back to the original photo,
$\overline K_i^{(a)}=(C_i^{(a)})^{-1}\widehat K_i^{(a)}$, so that the known shift
of the principal point is not counted as a model error. For poses, we compare
how each camera sits relative to every other camera. For a pair of views
$(i,j)$ with world-to-camera rotations $R$, the relative rotation is
$Q_{ij}=R_jR_i^\top$; with camera centers $\mathbf c_i=-R_i^\top t_i$, the
direction from camera $i$ to camera $j$, seen from camera $i$, is
$\mathbf u_{ij}=R_i(\mathbf c_j-\mathbf c_i)/\|\mathbf c_j-\mathbf c_i\|_2$.
With hats for predictions, the rotation and translation-direction errors are
\begin{align}
 e_R(i,j) &= \tfrac{180}{\pi}\cos^{-1}\!\left(
 \tfrac{\operatorname{tr}(\widehat Q_{ij}Q_{ij}^{\top})-1}{2}\right),
 \label{eq:rotation-error}\\
 e_t(i,j) &= \tfrac{180}{\pi}\cos^{-1}
 \!\left(\operatorname{clip}(\widehat{\mathbf u}_{ij}^{\top}
 \mathbf u_{ij},-1,1)\right).
 \label{eq:translation-error}
\end{align}
A scene's score is the median over its view pairs, and a dataset's score is the
median over scenes. These errors are unaffected by the arbitrary rotation,
translation, and scale of each run, and need no fitting to ground-truth
surfaces.

\paragraph{Depth and 3D points.}
A pixel $\mathbf x$ of the original photo corresponds to location
$C_i^{(a)}\mathbf x$ on the model's input, so we read the predicted depth there.
A crop should be neither credited nor blamed for pixels it never saw, so for
each scene we build one common mask: the pixels visible in every variant being
compared (the uncropped input, the crop, and its repair) that also have
ground-truth depth. On this mask we fit a single scale
$s^*=\operatorname{median}_{i,\mathbf x} D_i(\mathbf x)/\widehat D_i^{(a)}(C_i^{(a)}\mathbf x)$ across all views of the scene and report
\begin{equation}
  \mathrm{AbsRel}=\operatorname{mean}_{i,\mathbf x}
  \frac{|s^*\widehat D_i^{(a)}(C_i^{(a)}\mathbf x)-D_i(\mathbf x)|}
       {D_i(\mathbf x)}.
  \label{eq:depth-absrel}
\end{equation}
For 3D points, fitting a frame to the ground-truth surface would hide exactly
the errors we want to see, so we align the predicted points with one similarity
transform estimated from the cameras alone: paired rotations give the global
rotation, and camera centers give scale and translation. We then measure
accuracy and completeness on the same shared pixels. Filtering and sampling are
given in Sec.~\ref{sec:experiments}; scenes without valid points are left
undefined rather than counted as zero error.

\subsection{Separating the causes}
\label{sec:method-causes}
A drift in the outputs can have two different causes, and the audit separates
them with two controls.

\paragraph{Position or lost content?}
A crop moves the picture and removes part of it at the same time. Our control
keeps every original pixel, byte for byte and at its original scale, and only
changes where the picture sits on a larger square canvas: centered, moved to
the same edge in every view (shared), or to a different edge in each view
(independent). Content, canvas size, and the amount of padding are the same in
all three, so any difference comes from position alone.

\paragraph{Network or camera fitting?}
Both models turn their predicted geometry into cameras under the assumption
that the principal point is at the image center: DUSt3R's global alignment
keeps it fixed there, and VGGT's camera head constructs a centered principal
point. We therefore also recover cameras without this assumption. For DUSt3R,
we either let global alignment optimize the principal point or fix the
intrinsics to the correct transformed values $C_i^{(a)}K_i$; we also read
relative rotations directly from its raw pairwise point maps, before any global
alignment. For VGGT, we bypass the camera head and solve each camera by PnP with
RANSAC from its predicted per-pixel 3D points, using either its own predicted
intrinsics or the correct ones. Drift that survives the correct intrinsics must
come from the predicted 3D points themselves.

\subsection{Two tools built on the audit}
\label{sec:method-tools}
\paragraph{A failure score that needs no ground truth.}
If a model handled crops correctly, runs under different crops would agree on
the relative camera rotations once everything is mapped back to the original
photo, so disagreement between runs is a warning sign that needs no ground
truth. For a fixed set of variants $\mathcal V$, let $d_R(a,b)$ be the median
rotation difference of Eq.~\eqref{eq:rotation-error}, with the ground-truth and
predicted relative rotations replaced by those predicted under variants $a$ and
$b$. The score of variant $a$ is its median disagreement with all other
variants:
\begin{equation}
  s_{\mathrm{dis}}^{(a)}=
  \operatorname{median}_{b\in\mathcal V\setminus\{a\}} d_R(a,b).
  \label{eq:disagreement}
\end{equation}
It takes one model run per variant, and a larger score means less trust.

\paragraph{Undoing a known crop.}
When the crop is known, its effect on the coordinates can be undone, though not
the content it removed. We paste the cropped image back where it came from in
the original frame and fill everything else with a fixed neutral gray
$\boldsymbol\mu$:
\begin{equation}
  \widehat I_i(\mathbf{x})=
  \begin{cases}
    I'_i(A_i\mathbf{x}), & A_i\mathbf{x}\in\Omega'_i,\\
    \boldsymbol\mu, & \text{otherwise},
  \end{cases}
  \label{eq:canonical-repair}
\end{equation}
where $\Omega'_i$ is the cropped image's canvas. Because the repaired image
lives on the original canvas, its intended intrinsics are again $K_i$ rather
than $A_iK_i$. The mask $M_i(\mathbf{x})=\mathbf{1}[A_i\mathbf{x}\in\Omega'_i]$
is kept for evaluation only and is not given to the model. The repair cannot
restore the removed content and adds one interpolation and fill boundary, so
every repair result is paired with a control on uncropped input, and pose,
depth, and 3D points are reported separately.

\section{Experiments}
\label{sec:experiments}

We use the audit to answer three questions in turn: do the models notice a
crop (Sec.~\ref{sec:exp-main}), where does the error come from
(Sec.~\ref{sec:exp-recovery}), and can the audit's tools help
(Sec.~\ref{sec:exp-tools})?

\subsection{Setup}
\paragraph{Models and data.}
We test the official VGGT~\cite{wang2025vggt} and DUSt3R~\cite{wang2024dust3r}
checkpoints without any fine-tuning, on two standard multi-view benchmarks of
real scenes: ETH3D~\cite{schops2017eth3d} (13 scenes, four views each, with
scan-based depth) and DTU~\cite{jensen2014large} (the 22 standard evaluation
scans, three views each, with reference point clouds). DTU is held out: we
opened it only after every transform, score, threshold, and qualitative scene
had been fixed on ETH3D.

\paragraph{Crops.}
Each view is cropped in three ways that keep the same area: a centered crop; a
\emph{shared} off-center crop, at the same position in every view; and an
\emph{independent} off-center crop, at a different random position in each
view. Unless noted, crops keep 75\% of the width and height and are resized
back to the original size.

\paragraph{Metrics and statistics.}
The main metric is the relative rotation error
(Eq.~\eqref{eq:rotation-error}). Every comparison is paired: same model, scene,
and views, with only the preprocessing changed. We report medians over scenes
with 95\% scene-bootstrap intervals. Before opening DTU we fixed a threshold of
2 degrees, above which a crop counts as harmful. The full protocol, compute,
and complete tables are in the supplementary material.

\subsection{Do the models notice a crop?}
\label{sec:exp-main}
\label{sec:exp-canvas}
They do not. Table~\ref{tab:main} shows that a centered crop barely changes the
predicted cameras, but an independent off-center crop raises the rotation
error by 3--5 degrees for both models on both datasets, well above the
2-degree threshold, with intervals that exclude zero. A shared off-center crop
does roughly half as much harm, and the direction between cameras degrades in
the same way. The predicted principal point does not follow the crop, as
Eq.~\eqref{eq:camera-update} would require. The damage reaches the geometry
too: depth on ETH3D and VGGT's point cloud on DTU both get worse.

\begin{figure*}[t]
  \centering
  \includegraphics[width=0.94\textwidth]{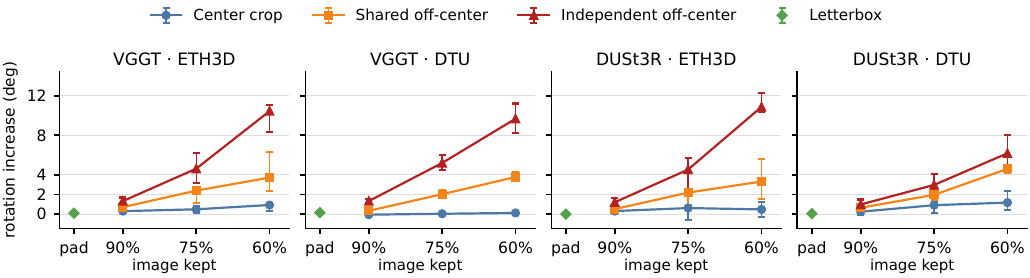}
  \caption{Rotation damage versus how much of the image is kept. Points are
  medians over scenes of the paired increase over the uncropped input; bars
  are 95\% scene-bootstrap intervals; the dashed line is the 2-degree
  threshold fixed before DTU was opened. Off-center crops cross it on both
  datasets; center crops and the letterbox never do.}
  \label{fig:mechanism-severity}
\end{figure*}

Figure~\ref{fig:mechanism-severity} shows that the harm grows as the
off-center crop tightens, while centered crops and the letterbox stay flat
near zero. What hurts is therefore not cropping itself but moving the
principal point, especially by a different amount in each view.

The pixel-preserving control of Sec.~\ref{sec:method-causes} confirms the
cause. Moving the picture without removing a single pixel breaks the cameras
even more than cropping does (Table~\ref{tab:support-control}), and the
independent placement produces the largest errors in this paper. The failure
comes from where the picture sits in the frame, not from the content that was
cut away.

\begin{table*}[t]
  \centering
  \caption{Main result for crops keeping 75\% of each view. Uncropped: median
  rotation error in degrees. $\Delta$: paired increase in rotation error over
  the uncropped input, median over scenes, with a 95\% scene-bootstrap
  interval for the independent crop. Last column: paired change in depth
  AbsRel ($\times100$) on ETH3D and in point accuracy\,/\,completeness (mm) on
  DTU, on pixels shared by all compared runs.}
  \label{tab:main}
  \setlength{\tabcolsep}{5pt}
  \begin{tabular}{llrrrrr}
    \toprule
    Model & Data & Uncropped & Center $\Delta$ & Shared $\Delta$ & Independent $\Delta$ [95\% CI] & Depth / points $\Delta$ \\
    \midrule
    VGGT   & ETH3D & 0.81 & +0.48 & +2.38 & +4.61 [3.13, 6.17] & +2.65 \\
    DUSt3R & ETH3D & 1.28 & +0.61 & +2.18 & +4.52 [2.13, 5.72] & +1.88 \\
    VGGT   & DTU   & 0.46 & +0.03 & +2.01 & +5.19 [4.44, 6.02] & +2.59 / +2.25 \\
    DUSt3R & DTU   & 2.05 & +0.90 & +1.95 & +2.96 [1.69, 4.08] & n.s.$^\dagger$ \\
    \bottomrule
  \end{tabular}
  \\[1pt]
  {\footnotesize $^\dagger$The strict point filter leaves 2 of 22 scenes
  undefined; on the rest the change is not significant.}
\end{table*}

\begin{table}[t]
  \centering
  \caption{Pixel-preserving control: paired rotation increase (degrees) over
  the centered placement, with 95\% intervals for the independent placement.}
  \label{tab:support-control}
  \setlength{\tabcolsep}{4pt}
  \begin{tabular}{llrr}
    \toprule
    Model & Data & Shared edge & Independent edge \\
    \midrule
    VGGT   & ETH3D & +5.17 & +17.23 [14.53, 20.54] \\
    DUSt3R & ETH3D & +3.87 & +14.54 [12.05, 18.42] \\
    VGGT   & DTU   & +1.74 & +10.78 [10.02, 11.30] \\
    DUSt3R & DTU   & +2.16 & +5.69 [4.98, 5.93] \\
    \bottomrule
  \end{tabular}
\end{table}

\subsection{Where does the error come from?}
\label{sec:exp-recovery}
Both models turn their predictions into cameras under a centered principal
point, so part of the drift could come from that step rather than from the
network. Table~\ref{tab:recovery} recovers the cameras without this
assumption, as described in Sec.~\ref{sec:method-causes}. For DUSt3R, letting
global alignment optimize the principal point does nothing, because the
optimizer barely moves it from the center, while fixing the intrinsics to
their correct values removes most of the drift. For VGGT, solving the cameras
from its own 3D points with its own predicted intrinsics reproduces the camera
head, so the head is not the bottleneck; with the correct intrinsics the drift
shrinks, but a large part remains, especially on DTU. The
centered-principal-point assumption thus explains most of DUSt3R's failure,
whereas much of VGGT's is already in its predicted 3D points.

\begin{table}[t]
  \centering
  \caption{Paired rotation increase (degrees) when the cameras are recovered
  with each model's default centered principal point or with the correct,
  transformed intrinsics (Sec.~\ref{sec:method-causes}), for the independent
  75\% crop and the independent placement of
  Table~\ref{tab:support-control}. Further recovery variants are in the
  supplementary material.}
  \label{tab:recovery}
  \setlength{\tabcolsep}{2.4pt}
  \small
  \begin{tabular}{llrrrr}
    \toprule
    & & \multicolumn{2}{c}{Indep.\ crop} & \multicolumn{2}{c}{Indep.\ placement} \\
    \cmidrule(lr){3-4}\cmidrule(lr){5-6}
    Model & Recovery & ETH3D & DTU & ETH3D & DTU \\
    \midrule
    VGGT   & Camera head    & +4.61 & +5.19 & +17.23 & +10.78 \\
           & PnP, correct $K$ & +1.40 & +3.53 & +4.75 & +5.80 \\
    \midrule
    DUSt3R & Global align.  & +4.52 & +2.96 & +14.54 & +5.69 \\
           & + correct $K$  & +1.11 & +1.30 & +2.32 & +0.65 \\
    \bottomrule
  \end{tabular}
\end{table}

\subsection{Can the audit help?}
\label{sec:exp-tools}
\label{sec:exp-repair}
\begin{figure*}[t]
  \centering
  \includegraphics[width=0.8\textwidth]{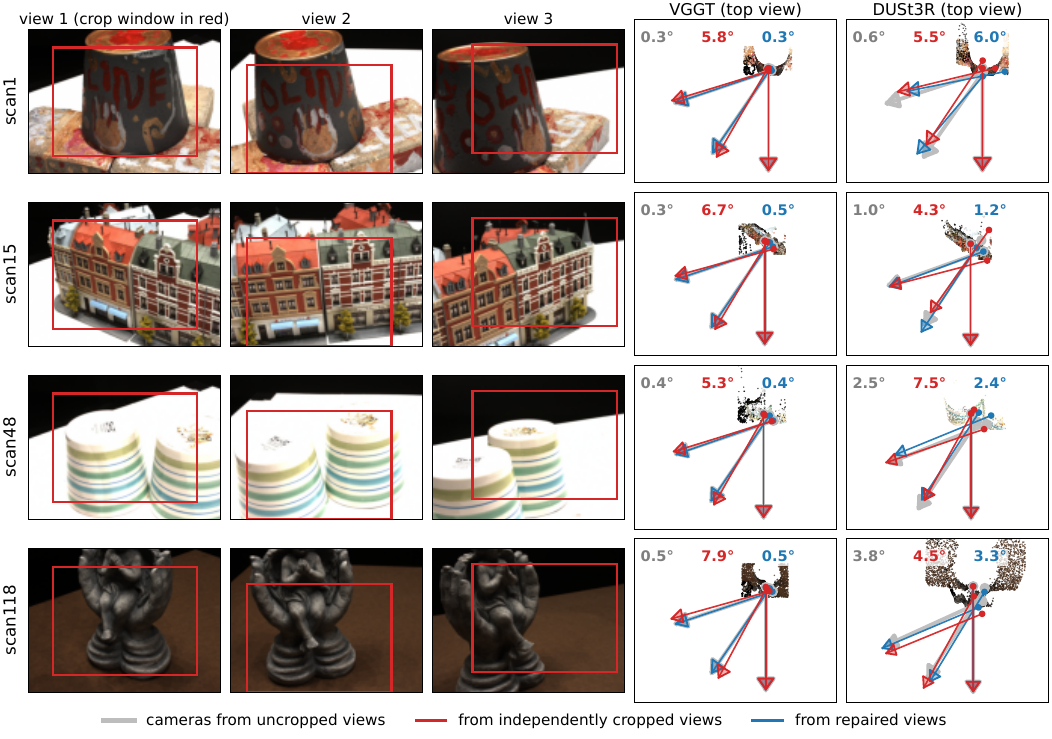}
  \caption{Four DTU scenes fixed before any model was run. Left: the three
  input views, with the independent 75\% crop window of each view in red.
  Right, for each model, a top view of the cameras predicted from the
  uncropped views (gray), the cropped views (red), and the repaired views
  (blue), all expressed relative to the first camera, together with the
  uncropped run's points from the first view. Each camera is drawn with its
  viewing ray; the dot marks where the ray reaches the scene. Numbers are
  median rotation errors in degrees. DUSt3R's imperfect repairs are kept.}
  \label{fig:qualitative-dtu}
\end{figure*}

Undoing a known crop (Sec.~\ref{sec:method-tools}) brings back most of the
lost rotation accuracy in every setting, and nearly all of it for VGGT
(Table~\ref{tab:repair}), while leaving uncropped input unchanged. It also
helps the geometry: it removes most of VGGT's added depth error on ETH3D and
returns its DTU point cloud to the uncropped quality. For DUSt3R the repair is
less reliable, as discussed in Sec.~\ref{sec:limitations}.
Figure~\ref{fig:qualitative-dtu} makes this visible: cameras from cropped views
turn away from the uncropped ones, and the repair turns them back, almost
exactly for VGGT and partly for DUSt3R.

\label{sec:exp-ranking}
To test the failure score, we score the four main cases of every DTU scene
(uncropped, centered, shared, and independent crop) and ask how well it ranks
failures above successes. Disagreement separates VGGT's failures almost
perfectly and far better than VGGT's own confidence; for DUSt3R it matches the
model's own confidence and beats simple cues such as the offset of the crop
(Table~\ref{tab:reliability}). It also holds on nine crop types that were not
used to design it (supplementary material).

\begin{table}[t]
  \centering
  \caption{Undoing a known independent 75\% crop. Median rotation errors
  (degrees) over scenes for uncropped, cropped, and repaired input.
  Recovered: median share of the crop's added error that the repair removes,
  computed per scene over the scenes the crop damaged.}
  \label{tab:repair}
  \setlength{\tabcolsep}{2.2pt}
  \begin{tabular}{llrrrr}
    \toprule
    Model & Data & Uncropped & Crop & Repaired & Recovered \\
    \midrule
    VGGT   & ETH3D & 0.81 & 5.27 & 1.45 & 0.90 \\
    DUSt3R & ETH3D & 1.28 & 5.67 & 2.93 & 0.69 \\
    VGGT   & DTU   & 0.46 & 5.58 & 0.50 & 0.99 \\
    DUSt3R & DTU   & 2.05 & 5.45 & 3.37 & 0.94 \\
    \bottomrule
  \end{tabular}
\end{table}

\begin{table}[t]
  \centering
  \caption{Ranking failures on held-out DTU: AUROC (higher is better) of our
  disagreement score, the model's own confidence (Native), the principal-point
  offset of the crop (Offset), and the crop type alone (Type). Failed: cases
  with a rotation error above 2 degrees, out of 88 per model.}
  \label{tab:reliability}
  \setlength{\tabcolsep}{4pt}
  \begin{tabular}{lrrrrr}
    \toprule
    Model & Failed & Disagreement & Native & Offset & Type \\
    \midrule
    VGGT   & 23/88 & .998 & .647 & .964 & .971 \\
    DUSt3R & 59/88 & .855 & .855 & .712 & .583 \\
    \bottomrule
  \end{tabular}
\end{table}

\section{Limitations}
\label{sec:limitations}

\paragraph{Scope of the evidence.}
Our crops are controlled interventions; we do not measure how often such crops
occur in deployed pipelines. The evidence covers two models, 13 ETH3D scenes,
22 DTU scans, and three or four views per scene, and the size of the effect may
differ for other models, numbers of views, resolutions, training
preprocessing, or domains. The pixel-preserving control was designed after we
saw the ETH3D crop results.

\paragraph{Limits of the tools.}
The repair cannot bring back pixels that were cut away, and it adds a gray
border. It is reliable for VGGT but makes DUSt3R's rotation worse than the
crop in about a quarter of the scenes, and its benefit for depth is smaller
than for rotation. The failure score ranks only the crop types we tested,
needs one model run per variant, is not a calibrated probability, and for
DUSt3R ties the model's own confidence. Our point metric is not an official
MVS benchmark score, and the strict filter leaves some DUSt3R scenes
undefined. Finally, DUSt3R's code and weights carry a non-commercial license,
so we release only our adapter, protocol, hashes, and lightweight results.

\section{Conclusion}
\label{sec:conclusion}

Cropping, a step that pipelines perform but rarely record, changes the
camera, and two leading feed-forward models do not
account for it. Off-center crops cost both models several degrees of camera
accuracy; the cause is the position of the picture rather than the content
removed, and the centered principal-point assumption explains only part of
it. Undoing a known crop recovers most of the lost rotation accuracy, and
disagreement across crops flags failures without ground truth. Pipelines should log every image transform and treat it as part of the camera.

{
  \footnotesize
  \renewcommand{\baselinestretch}{0.97}\selectfont
  \setlength{\bibsep}{0pt}
  \bibliographystyle{ieeenat_fullname}
  \bibliography{main}
}

\end{document}